\pdfoutput=1

\documentclass[10pt,twocolumn,letterpaper]{article}
\usepackage[T1]{fontenc}
\usepackage[pagenumbers]{cvpr}
\newcommand{\method}{PhysEvent\xspace}
\newcommand{\sg}{\operatorname{sg}}

\newcommand{\para}[1]{\smallskip\noindent\textbf{#1}\ }

\definecolor{cvprblue}{rgb}{0.21,0.49,0.74}
\usepackage[breaklinks,colorlinks,allcolors=cvprblue]{hyperref}
\def\confName{CVPR}
\def\confYear{2027}

\title{PhysEvent: Learning Physical Dynamics from\\Privileged Event Observations}

\author{%
Shuo Zhang\textsuperscript{1,\ensuremath{*}},\enspace
Tianlin Zhang\textsuperscript{2,\ensuremath{\dagger}},\enspace
Guiqin Zhao\textsuperscript{2},\enspace
Hengtong Hu\textsuperscript{2},\enspace
Biyang Liu\textsuperscript{2},\enspace
Jianxin Huang\textsuperscript{2}\\[3pt]
Yifei Qian\textsuperscript{2},\enspace
Fengxiang Yang\textsuperscript{2},\enspace
Yang Cai\textsuperscript{2},\enspace
Kongming Liang\textsuperscript{1,\ensuremath{\dagger}},\enspace
Zhanyu Ma\textsuperscript{1}\\[5pt]
\textsuperscript{1}Beijing University of Posts and Telecommunications
\qquad
\textsuperscript{2}Team Matrix\\[4pt]
{\small\textbf{Code:}\enspace\url{https://github.com/surekling666-max/PhysEvent}}
}

\hypersetup{
    pdftitle={PhysEvent: Learning Physical Dynamics from Privileged Event Observations},
    pdfauthor={Shuo Zhang, Tianlin Zhang, Guiqin Zhao, Hengtong Hu, Biyang Liu, Jianxin Huang, Yifei Qian, Fengxiang Yang, Yang Cai, Kongming Liang, Zhanyu Ma}
}

\begin{document}

\makeatletter
\apptocmd{\@maketitle}{\noindent\begin{minipage}{\textwidth}
\centering
\includegraphics[width=\linewidth]{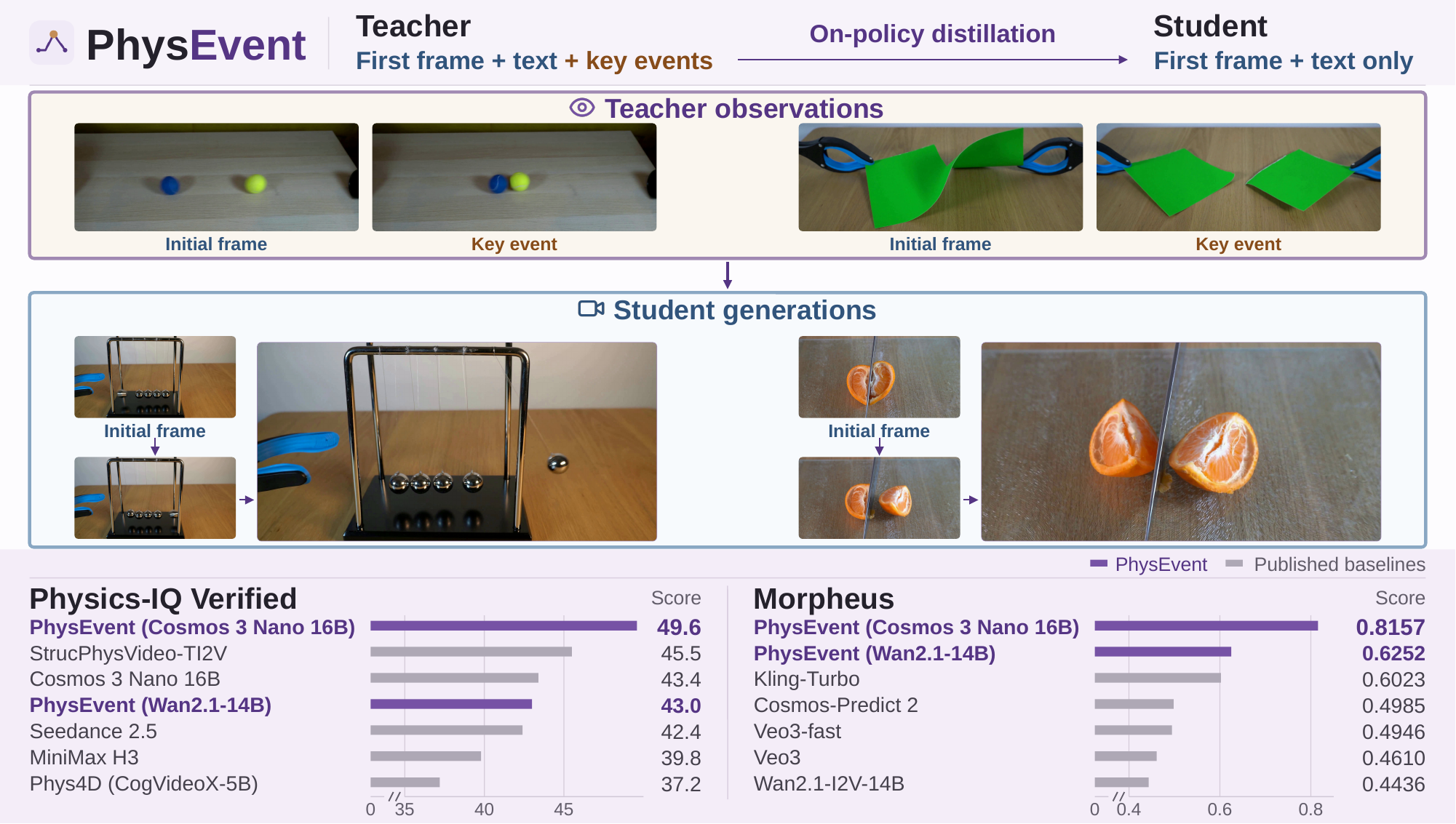}
\captionsetup{hypcap=false}
\captionof{figure}{\textbf{PhysEvent overview and benchmark results.}
PhysEvent trains a student video generator via on-policy distillation from a teacher conditioned on privileged key event frames.
\textbf{Top:} Physical understanding is distilled from a teacher that observes both initial (blue) and key event (brown) frames from training videos (upper box). Using only the first frame and text, our student model then generates unseen scenes (lower box) demonstrating accurate collision response (left) and cutting-induced separation (right).
\textbf{Bottom:} Physics-IQ Verified and Morpheus benchmark scores compared against published baselines; see Sec.~\ref{sec:experiments} and Table~\ref{tab:main} for experimental details.}

\label{fig:teaser}
\end{minipage}\par\vspace{4pt}
}{}{}
\makeatother
\maketitle

\begingroup
\renewcommand{\thefootnote}{\fnsymbol{footnote}}
\footnotetext[1]{Work done during internship at Team Matrix.}
\footnotetext[2]{Corresponding authors.}
\endgroup

\begingroup
\hyphenpenalty=1000
\emergencystretch=1em

\begin{abstract}
Generating physically plausible videos requires accurately modeling key transitions, such as contact, release, and separation, to govern subsequent motion. Failing to capture these dynamics can yield visually realistic videos with broken physics. In image-to-video generation, this is particularly challenging because the initial image and text prompt offer only limited clues about when transitions occur and how motion unfolds. While ground-truth training videos record these transitions, standard supervised fine-tuning (SFT) underutilizes them. Simply upweighting keyframes provides only data-level supervision that fits isolated training samples rather than imparting transferable knowledge of how physical interactions unfold. 
Instead of fitting data targets directly, matching a privileged teacher's output distribution via on-policy distillation offers an effective alternative to transfer interaction-aware video priors along student rollouts. Motivated by this, we introduce PhysEvent, a privileged-observation distillation framework for physically plausible video generation. We first adapt a teacher model to accept sparse future frames as extra conditioning. Then, through on-policy distillation along the student's own denoising trajectory, the teacher leverages these privileged observations to provide interaction-aware prediction targets at student-visited states, while the student relies solely on the initial image and text during both training and inference. Furthermore, since sparse uniform or random sampling often captures redundant steady states while missing brief, critical interaction changes, we develop an event-based selection strategy that specifically samples frames around key physical transitions to provide the most informative teacher context. Evaluated on the Physics-IQ Verified and Morpheus benchmarks across Wan and Cosmos backbones, PhysEvent consistently outperforms pretrained and SFT baselines, with our event-based selection bringing further gains over uniform and random strategies.
\end{abstract}

\section{Introduction}
\label{sec:intro}

Visual realism in generated videos does not guarantee physically plausible interactions~\cite{bansal2026videophy2,motamed2026physics}. For example, a billiard ball may pass straight through another instead of deflecting upon contact. In image-to-video generation, the first frame and text provide only partial evidence about subsequent motion and interaction outcomes. While future keyframes can be predicted at inference time to guide video generation, the effectiveness of such guidance depends on both the physical plausibility of the predicted states and the generator's ability to synthesize coherent transitions between them. Training videos, however, already record how these physical interactions unfold. This motivates exploiting recorded observations during training without requiring keyframe prediction or conditioning at inference.

A straightforward way to construct such supervision is to add or upweight keyframe losses during supervised fine-tuning, placing greater emphasis on specific interaction instances. While helpful, this approach provides only data-level supervision, which primarily guides the model to fit the training samples rather than acquiring transferable knowledge of how physical interactions unfold. Instead of fitting data targets directly, supervising the student with a teacher's output distribution offers a more effective way to transfer such knowledge, as demonstrated in demonstration-conditioned distillation~\cite{shenfeld2026selfdistillation,zhu2026selfdistillation} and learning using privileged information~\cite{vapnik2009lupi,lopezpaz2016generalized}. Motivated by this, we use sparse recorded frames to elicit interaction-aware predictions from a video teacher. The teacher combines this interaction evidence with its learned video prior to predict denoising directions for the student's current latent state. The resulting supervision conveys how the teacher handles physical interactions across generated states, going beyond matching targets from individual training videos. We adopt on-policy distillation to transfer this capability along the student's own generation trajectories, while keeping the student conditioned only on the first frame and text.

To this end, we introduce \textbf{PhysEvent}, a framework that combines privileged teacher observations with on-policy distillation (OPD) to train video generators. Our central idea is to enrich the teacher's context with sparse observations from training videos and use its predictions to supervise the student's own denoising trajectories. The teacher is first adapted to sparse-frame conditioning and then frozen for OPD. Operating on only the first frame and text, the student generates its own rollout trajectories. At states visited by the student, the teacher receives additional frames from the corresponding training video and provides predictions at the same latent state and noise level. Following same-state prediction matching in on-policy diffusion distillation~\cite{li2026cfgopd}, these predictions supervise transitions along the student's trajectory. Thus, additional observations determine the context available to the teacher, while the student's trajectory determines where supervision is applied. Their benefit is transferred through student parameter updates, preserving first-frame-and-text-only student inputs throughout both training and deployment.

The choice of observation frames also affects the denoising supervision provided by the teacher. Uniform and random sampling offer straightforward choices, but do not explicitly prioritize changes in physical interactions. Events such as contact, release, and separation mark critical transitions that govern subsequent motion: contact can alter an object's trajectory, while separation allows previously connected parts to move independently. We therefore develop an event-based observation selection policy that identifies candidate frames through offline event localization and filters them by confidence and temporal spacing. This policy focuses the teacher's context on key interaction changes while reducing redundant observations. Figure~\ref{fig:overview} illustrates the overall framework. We evaluate \method\ on Physics-IQ Verified~\cite{radsch2026verified} and Morpheus~\cite{tragoudaras2026morpheus} using Wan~\cite{wan2025} and Cosmos 3~\cite{nvidia2026cosmos3} backbones. 
Combining privileged observations with on-policy distillation consistently improves the student generator over pretrained, supervised fine-tuned, and standard OPD baselines. Moreover, event-based selection brings further gains over uniform and random sampling, enabling our final Event models to achieve the highest scores across all settings.

In summary, our main contributions are as follows:
\begin{itemize}
    \item We introduce \textbf{PhysEvent}, a framework that combines privileged teacher observations with on-policy trajectory distillation to train video generators, leveraging sparse video frames as teacher context while preserving first-frame-and-text-only student inputs.

    \item We develop \textbf{an event-based observation selection strategy} that focuses teacher context on key physical transitions rather than sampling agnostically, demonstrating consistent gains over uniform and random sampling.

    \item We achieve \textbf{superior performance over pretrained and fine-tuned baselines} on Physics-IQ Verified and Morpheus across both Wan and Cosmos backbones.
\end{itemize}

\par
\endgroup

\section{Related Work}
\label{sec:related}

\para{Physics-aware video generation and evaluation.}
Evaluating physical dynamics in video generators~\cite{wan2025} extends beyond general commonsense benchmarks~\cite{bansal2025videophy,bansal2026videophy2,meng2025phygenbench,li2025worldmodelbench} to complementary fine-grained tests: reference agreement in Physics-IQ~\cite{motamed2026physics,radsch2026verified} and trajectory invariants in Morpheus~\cite{tragoudaras2026morpheus}. Existing methods improve physical plausibility via specialized post-training with simulations, rewards, or structured descriptions~\cite{li2025pisa,wang2025wisa,lu2026physislang,awomo2026strucphysvideo}, or by conditioning generation on external guidance such as forces, trajectories, physics engines, and planned keyframes or events~\cite{gillman2025forceprompting,li2025magicmotion,wang2025physctrl,liu2024physgen,yang2025vlipp,zhuang2026causalmotion,wang2026coect}. Without relying on explicit control signals or inference-time planning, \method\ internalizes interaction dynamics from privileged event frames during training while retaining first-frame-and-text inference, validated across both Physics-IQ Verified and Morpheus.

\para{Predictive physical representations.}
Motivated by intuitive physics emerging in self-supervised video encoders~\cite{assran2025vjepa2,garrido2025intuitivephysics}, recent generators align denoising states or spatiotemporal token relations with pretrained visual features~\cite{yu2025repa,zhang2025videorepa}, or jointly evolve video tokens alongside latent dynamics and future-supervised registry slots~\cite{shen2026phantom,kim2026physicalregistry}. Instead of aligning intermediate representations or auxiliary latents, \method\ converts privileged observations directly into teacher denoising targets along the student's sampling trajectory.

\para{Privileged and on-policy distillation.}
Distillation and privileged learning transfer training-only teacher knowledge to a student~\cite{hinton2015distillation,vapnik2009lupi,lopezpaz2016generalized}, recently extended to reference-conditioned on-policy rollouts in language models~\cite{zhao2026selfdistilled,tian2026context}. While diffusion distillation typically accelerates sampling~\cite{song2023consistency,yin2024dmd}, recent works explore training on self-generated context~\cite{huang2025selfforcing} and same-state matching under asymmetric conditioning~\cite{li2026cfgopd}. Building on same-state matching, \method\ pairs event-selected privileged context with on-policy rollouts, supervising key physical transitions directly at student-visited denoising states.

\section{Method}
\label{sec:method}

\begin{figure*}[!ht]
\centering
\includegraphics[width=\textwidth]{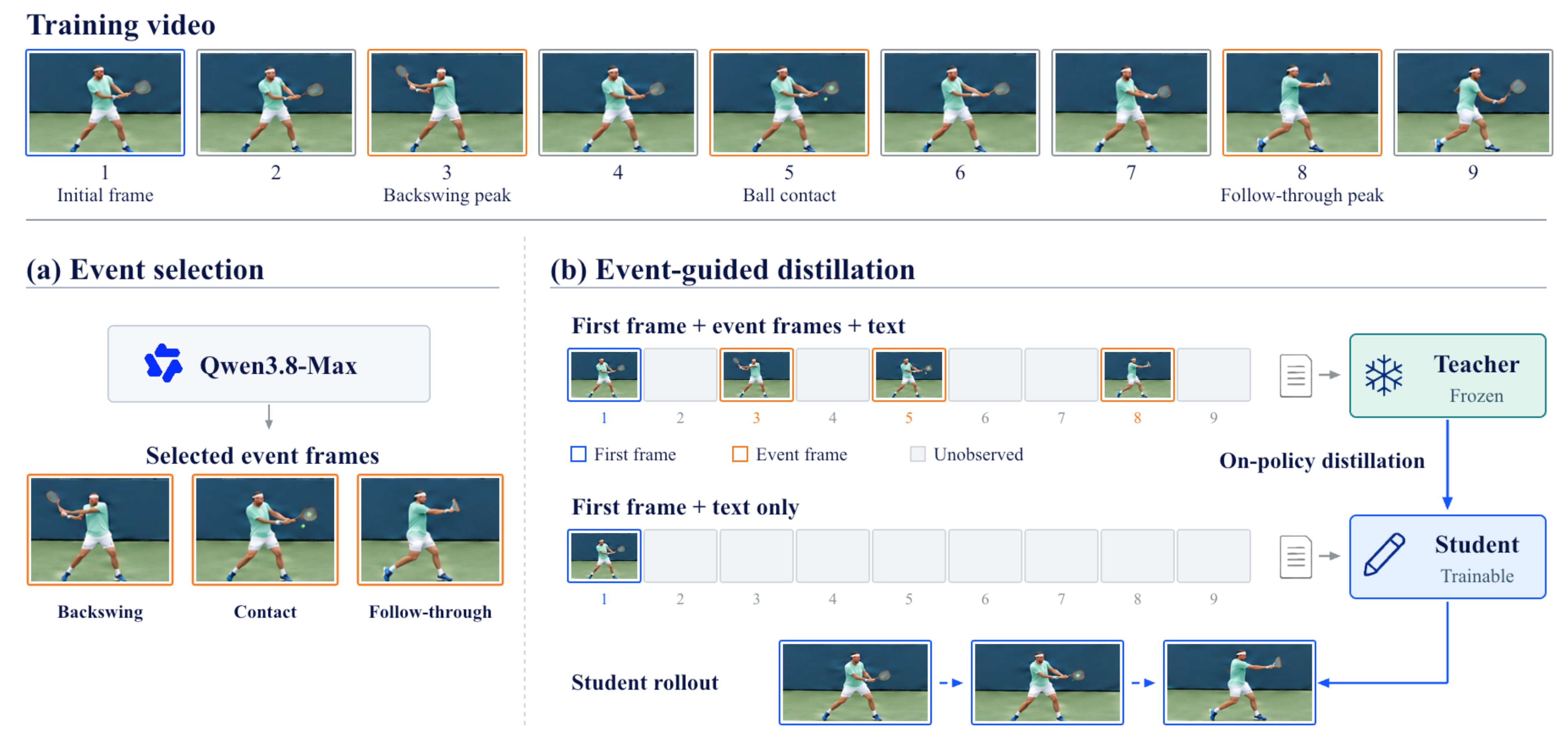}
\caption{\textbf{\method\ training framework.} 
To provide informative interaction context for the frozen teacher, we use Qwen3.8-Max to localize key physical transitions in training videos, followed by confidence and temporal-spacing filtering to extract sparse event frames. 
Operating solely on the first frame and text, the trainable student generates its own rollout trajectory and updates its parameters by matching the event-conditioned teacher's denoising predictions at each visited state and noise level.}
\label{fig:overview}
\end{figure*}

As illustrated in Figure~\ref{fig:overview}, we propose \textbf{\method}, a framework that combines privileged teacher observations with on-policy trajectory distillation for image-to-video generation. Specifically, during training, sparse frames from recorded videos provide additional context to a frozen teacher (Section~\ref{sec:teacher}), whose predictions supervise the student along its own denoising trajectories (Section~\ref{sec:opd}). While the student's rollout determines where supervision is applied, an observation selection policy $\pi$ governs what interaction evidence the teacher receives. Accordingly, we instantiate $\pi$ with an event-based selection strategy in Section~\ref{sec:events} and present a theoretical analysis in Section~\ref{sec:analysis}.

\subsection{Privileged Observation Conditioning}
\label{sec:teacher}

For a training video $V=(v_0,\ldots,v_{T-1})$ with text $c$, the student's available condition is
\begin{equation}
 h=(v_0,c).
 \label{eq:condition}
\end{equation}
During training, the teacher additionally receives a sparse set of observations $\mathcal K(V)$, consisting of frames and their timestamps drawn from the recorded continuation. The teacher's condition is $h_T=(h,\mathcal K(V))$, whereas the student receives $h$ alone. This separation follows learning using privileged information and generalized distillation~\cite{vapnik2009lupi,lopezpaz2016generalized}: teacher-side evidence can influence student learning without becoming an inference requirement.

These observations provide explicit visual evidence of subsequent motion and interaction outcomes beyond what is available from $h$ alone. We represent them as a sparse video condition: the first image and additional frames occupy their corresponding temporal positions, while unobserved positions are masked. The timestamps align the observations with the generated video's timeline.

Before distillation, we adapt the teacher to sparse-frame conditioning through supervised fine-tuning, using sparse video conditions and complete videos as prediction targets. The adapted teacher is then frozen to supervise student distillation. Teacher adaptation and student distillation thus use different supervision signals: the former learns from full-video targets under sparse conditioning, whereas the latter learns from teacher predictions at student-generated noisy states. In this way, additional observations inform the teacher's supervision, and their influence is transferred into student parameters.

\subsection{On-Policy Transfer on Student Trajectories}
\label{sec:opd}

With the adapted teacher frozen, we transfer the benefit of privileged observations $\mathcal K(V)$ through teacher supervision on student-generated states. The student initializes from the corresponding pretrained Base checkpoint. Let $u_\theta(x,\sigma;h)$ and $u_\phi(x,\sigma;h_T)$ denote student and frozen-teacher predictions after conversion to the sampler's update parameterization. Starting from an initial pure-noise latent $x_0$ (at noise level $\sigma_0$), the student advances its own denoising trajectory:
\begin{align}
 x_{j+1}
 &=x_j+\Delta\sigma_j u_\theta(x_j,\sigma_j;h),
 \label{eq:rollout}\\
 \Delta\sigma_j&=\sigma_{j+1}-\sigma_j.
 \nonumber
\end{align}
Here $j$ indexes denoising steps along the trajectory rather than temporal frame positions within the video. Because each denoising state $x_j$ represents the full-video latent at a particular noise level, the same temporal observations can inform teacher predictions across different noise levels. The rollout is computed without a backward graph and uses only student predictions. Consequently, the states used for supervision are visited by a generator operating with the same input condition available at deployment.

Following same-state prediction matching in on-policy diffusion distillation~\cite{li2026cfgopd}, we query the teacher at selected states along this trajectory. Let $\bar x_j=\sg(x_j)$, where $\sg$ denotes stop-gradient. At the same detached state and noise level, we evaluate the teacher with $h_T$ and recompute the student prediction with $h$. Their one-step predictions are
\begin{align}
 \mu_j^S
 &=\bar x_j+\Delta\sigma_j u_\theta(\bar x_j,\sigma_j;h),
 \label{eq:studentstep}\\
 \mu_j^T
 &=\bar x_j+\Delta\sigma_j u_\phi(\bar x_j,\sigma_j;h_T).
 \label{eq:teacherstep}
\end{align}
Evaluating both models at a common state and noise level applies the teacher's privileged context directly to the transition being learned by the student. Rather than fitting isolated ground-truth videos as in SFT, the teacher provides interaction-aware denoising targets at the exact states where the student's rollout faces physical ambiguity, while the trajectory itself remains driven entirely by the student. For selected supervision-step indices $\mathcal S$, we minimize
\begin{align}
 \ell_j
 &=\frac12\operatorname{mean}
 \left[(\mu_j^S-\sg(\mu_j^T))^2\right],
 \label{eq:loss}\\
 \widehat L
 &=\frac{1}{|\mathcal S|}\sum_{j\in\mathcal S}\ell_j.
 \label{eq:sampleloss}
\end{align}
The mean is over latent elements. Gradients update only the recomputed student prediction; both teacher targets and visited states remain detached. Privileged observations therefore affect the supervision through teacher predictions, with their influence transferred into student parameters. At inference, the student generates videos from $h$ alone without requiring either the teacher or privileged observations.

\subsection{Event-Based Observation Selection}
\label{sec:events}

While on-policy distillation determines where supervision is applied, the quality of teacher targets critically depends on which frames are included in $\mathcal K(V)$. Uniform and random sampling provide additional context about the recorded continuation, but neither accounts for when physical interactions actually change. Consequently, they often capture redundant observations of persistent states while missing brief transitions that govern subsequent motion. We therefore prioritize events such as contact onset, release from support, separation, and changes in deformation. Observations around these moments can reveal whether an object remains supported or whether previously connected parts have separated, providing informative context for teacher supervision. To identify these moments, we use Qwen3.8-Max~\cite{qwen38} as an offline vision-language annotator to localize candidate events in training videos and assign confidence scores and usability flags. We retain the central event anchors that pass filtering to construct
\begin{equation}
 \mathcal K_e(V)
 =\{(\tau_i,v_{\tau_i})\}_{i=1}^{m(V)},
 \label{eq:keyframes}
\end{equation}
where $m(V)$ is the number of selected event frames, $\tau_i$ denotes the frame index of the $i$-th observation, and $v_{\tau_i}$ is the corresponding video frame.

Candidate anchors are filtered based on usability, confidence, and temporal validity, with a minimum temporal-spacing constraint to reduce redundant observations. Selected frames use the same temporal sampling and spatial crop as the training video, keeping teacher observations aligned with the target continuation. While the offline annotator also outputs coarse pre-/post-event boundaries and event types as filtering metadata during data preparation, the teacher's conditioning interface receives only the selected visual observations at their temporal positions, and no annotator is needed at inference.

\subsection{Analysis of Privileged Observation Supervision}
\label{sec:analysis}

We analyze teacher-target fidelity at denoising step $j$ under a fixed joint distribution $q$ over training videos, student rollouts, and observation-policy randomness. Let $C_j=(h,\bar x_j,\sigma_j)$ denote the student context, $T_{\pi,j}=u_\phi(\bar x_j,\sigma_j;(h,\mathcal K_\pi(V)))$ the frozen teacher's prediction under policy $\pi$, and $Y_j$ a square-integrable reference denoising target for the desired continuation. Define the Bayes-optimal predictors without and with additional observations as $f_0=\mathbb E_q[Y_j\mid C_j]$ and $f_\pi=\mathbb E_q[Y_j\mid C_j,\mathcal K_\pi]$, yielding a Bayes error reduction of $\mathcal G_\pi=\mathbb E_q\|f_\pi-f_0\|_2^2\geq0$. With teacher target error $\mathcal R_\phi(\pi)=\mathbb E_q\|Y_j-T_{\pi,j}\|_2^2$ and approximation error $\varepsilon_\phi(\pi)=\mathbb E_q\|T_{\pi,j}-f_\pi\|_2^2$, conditional-expectation orthogonality gives
\begin{equation}
  \mathcal R_\phi(0)-\mathcal R_\phi(\pi) = \mathcal G_\pi+\varepsilon_\phi(0)-\varepsilon_\phi(\pi),
  \label{eq:extra-frame-benefit}
\end{equation}
where $0$ denotes the no-extra-observation policy. Thus, additional observations improve teacher-target fidelity whenever their uncertainty reduction $\mathcal G_\pi$ exceeds any increase in teacher approximation error $\varepsilon_\phi(\pi)-\varepsilon_\phi(0)$.

To compare event-based selection ($e$) against a baseline policy ($b$, \eg, uniform or random sampling), suppose event observations are predictively sufficient relative to baseline observations:
\begin{equation}
  \mathbb E_q[Y_j\mid C_j,\mathcal K_e,\mathcal K_b] = \mathbb E_q[Y_j\mid C_j,\mathcal K_e] = f_e.
  \label{eq:event-sufficiency}
\end{equation}
By the tower property ($\mathbb E_q[f_e\mid C_j,\mathcal K_b]=f_b$) and conditional-expectation orthogonality, the information gain over the baseline satisfies $\mathcal G_e-\mathcal G_b = \mathbb E_q\|f_e-f_b\|_2^2\geq0$. Combining this identity with Eq.~\eqref{eq:extra-frame-benefit} yields
\begin{equation}
  \mathcal R_\phi(b)-\mathcal R_\phi(e) = \mathbb E_q\|f_e-f_b\|_2^2 + \varepsilon_\phi(b)-\varepsilon_\phi(e).
  \label{eq:event-target-benefit}
\end{equation}
Consequently, event selection yields strictly more accurate teacher targets whenever $\varepsilon_\phi(e)-\varepsilon_\phi(b) < \mathbb E_q\|f_e-f_b\|_2^2$. Together, Eqs.~\eqref{eq:extra-frame-benefit} and~\eqref{eq:event-target-benefit} directly underpin our two core design choices: event selection maximizes $\mathbb E_q\|f_e-f_b\|_2^2$ by capturing key interaction transitions, while sparse-condition teacher adaptation suppresses $\varepsilon_\phi(e)$.

\begin{table*}[!t]
\centering
\caption{\textbf{Main results on Physics-IQ Verified and Morpheus.} We compare the single-frame I2V performance of \method\ with existing video generation models. Our models use Wan2.1-I2V-14B and Cosmos 3 Nano 16B backbones. \textsuperscript{*} denotes results from public sources.}
\label{tab:main}
\small
\setlength{\tabcolsep}{3pt}
\renewcommand{\arraystretch}{1.12}
\begin{minipage}[t]{0.48\textwidth}
\centering
\begin{tabular*}{\linewidth}{@{\extracolsep{\fill}}lc@{}}
\toprule
\multicolumn{2}{c}{\textbf{Physics-IQ Verified}} \\
\cmidrule(lr){1-2}
Model & Verified score $\uparrow$ \\
\midrule
CogVideoX-5B~\cite{yang2025cogvideox} & $31.8 \pm 1.5$\textsuperscript{*} \\
Cosmos 3 Edge~\cite{nvidia2026cosmos3} & $32.7 \pm 1.1$\textsuperscript{*} \\
HunyuanVideo 1.5~\cite{hunyuanvideo2025} & $33.4 \pm 0.8$\textsuperscript{*} \\
Grok Imagine Video~\cite{xai2026grokimagine} & $34.8 \pm 0.6$\textsuperscript{*} \\
Phys4D (CogVideoX-5B)~\cite{lu2026phys4d} & $37.2 \pm 2.0$\textsuperscript{*} \\
MiniMax H3~\cite{minimax2026h3} & $39.8 \pm 0.3$\textsuperscript{*} \\
Seedance 2.5~\cite{bytedance2026seedance25} & $42.4 \pm 0.8$\textsuperscript{*} \\
\textbf{\method\ (Wan2.1-14B)} & $\mathbf{43.0   \pm 1.4}$ \\
Cosmos 3 Nano 16B~\cite{nvidia2026cosmos3} & $43.4 \pm 0.9$ \\
StrucPhysVideo-TI2V~\cite{awomo2026strucphysvideo} & $45.5 \pm 0.4$\textsuperscript{*} \\
\textbf{\method\ (Cosmos 3 Nano 16B)} & $\mathbf{49.6 \pm 0.6}$ \\
\bottomrule
\end{tabular*}
\end{minipage}\hfill
\begin{minipage}[t]{0.48\textwidth}
\centering
\begin{tabular*}{\linewidth}{@{\extracolsep{\fill}}lc@{}}
\toprule
\multicolumn{2}{c}{\textbf{Morpheus}} \\
\cmidrule(lr){1-2}
Model & Morpheus score $\uparrow$ \\
\midrule
LTX-Video~\cite{hacohen2024ltx} & $0.2792$\textsuperscript{*} \\
CogVideoX-5B~\cite{yang2025cogvideox} & $0.3208$\textsuperscript{*} \\
PyramidalFlow~\cite{jin2025pyramidal} & $0.3391$\textsuperscript{*} \\
Cosmos-Predict 1~\cite{nvidia2025cosmosworldfoundationmodel} & $0.3653$\textsuperscript{*} \\
Wan2.1-I2V-14B~\cite{wan2025} & $0.4436$\textsuperscript{*} \\
Veo3~\cite{google2025veo3} & $0.4610$\textsuperscript{*} \\
Veo3-fast~\cite{fortin2025veo3fast} & $0.4946$\textsuperscript{*} \\
Cosmos-Predict 2~\cite{nvidia2025cosmospredict2} & $0.4985$\textsuperscript{*} \\
Kling-Turbo~\cite{kuaishou2025kling25turbo} & $0.6023$\textsuperscript{*} \\
\textbf{\method\ (Wan2.1-14B)} & $\mathbf{0.6252}$ \\
\textbf{\method\ (Cosmos 3 Nano 16B)} & $\mathbf{0.8157}$ \\
\bottomrule
\end{tabular*}
\end{minipage}
\end{table*}

\begin{figure*}[!t]
\centering
\includegraphics[page=1,width=\textwidth,height=\textheight,keepaspectratio]{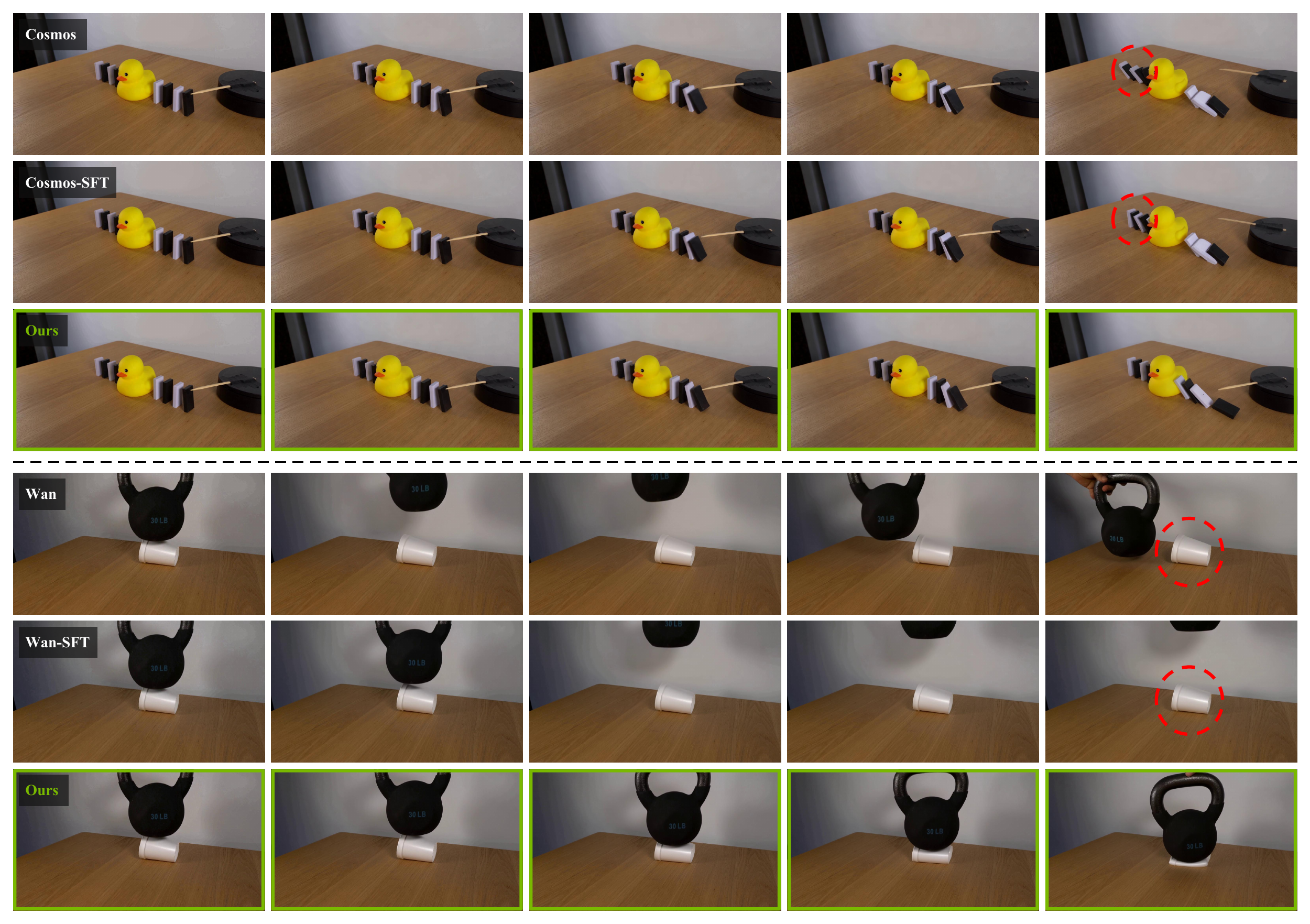}
\caption{\textbf{Qualitative comparisons.} Compared with Base and standard SFT, \method\ produces the most physically consistent results across both Wan and Cosmos backbones.}
\label{fig:qualitative}
\end{figure*}

\begin{table*}[!t]
\centering
\caption{\textbf{Training and observation ablations.} We compare training configurations and observation selection strategies on Physics-IQ Verified and Morpheus using Wan2.1-I2V-14B and Cosmos 3 Nano 16B. Uniform, Random, and Event use matched observation counts and the same frozen teacher.}
\label{tab:selection}
\label{tab:morpheus}
\small
\setlength{\tabcolsep}{3pt}
\renewcommand{\arraystretch}{1.12}
\begin{minipage}[t]{0.49\textwidth}
\centering
\begin{tabular*}{\linewidth}{@{\extracolsep{\fill}}lcc@{}}
\toprule
\multicolumn{3}{c}{\textbf{Physics-IQ Verified}} \\
\cmidrule(lr){1-3}
Training configuration & Wan & Cosmos \\
\midrule
Base
    & $33.0 \pm 3.7$ & $43.4 \pm 0.9$ \\
SFT
    & $35.0 \pm 2.5$ & $45.5 \pm 0.6$ \\
SFT (Keyframe)
    & $34.8 \pm 0.8$ & $46.0 \pm 0.3$ \\
SFT + Keyframe Loss
    & $37.3 \pm 0.8$ & $46.3 \pm 0.7$ \\
\midrule
SFT Teacher
    & $34.6 \pm 1.9$ & $45.9 \pm 0.4$ \\
No Extra Frames
    & $36.3 \pm 2.9$ & $45.3 \pm 0.3$ \\
Uniform
    & $40.2 \pm 3.4$ & $47.9 \pm 0.5$ \\
Random
    & $40.8 \pm 1.5$ & $47.2 \pm 0.7$ \\
Event (Off-policy)
    & $41.7 \pm 1.6$ & $48.2 \pm 0.5$ \\
\addlinespace[3pt]
\textbf{Event (Ours)}
    & $\mathbf{43.0 \pm 1.4}$ & $\mathbf{49.6 \pm 0.6}$ \\
\bottomrule
\end{tabular*}
\end{minipage}\hfill
\begin{minipage}[t]{0.49\textwidth}
\centering
\begin{tabular*}{\linewidth}{@{\extracolsep{\fill}}lcc@{}}
\toprule
\multicolumn{3}{c}{\textbf{Morpheus}} \\
\cmidrule(lr){1-3}
Training configuration & Wan & Cosmos \\
\midrule
Base
    & $0.4436$ & $0.7228$ \\
SFT
    & $0.4836$ & $0.7588$ \\
SFT (Keyframe)
    & $0.5074$ & $0.7567$ \\
SFT + Keyframe Loss
    & $0.5401$ & $0.7750$ \\
\midrule
SFT Teacher
    & $0.5174$ & $0.7637$ \\
No Extra Frames
    & $0.5381$ & $0.7737$ \\
Uniform
    & $0.5614$ & $0.7807$ \\
Random
    & $0.5669$ & $0.7782$ \\
Event (Off-policy)
    & $0.5879$ & $0.7944$ \\
\addlinespace[3pt]
\textbf{Event (Ours)}
    & $\mathbf{0.6252}$ & $\mathbf{0.8157}$ \\
\bottomrule
\end{tabular*}
\end{minipage}
\end{table*}

\begin{figure*}[!t]
\centering
\includegraphics[width=\textwidth,height=\textheight,keepaspectratio]{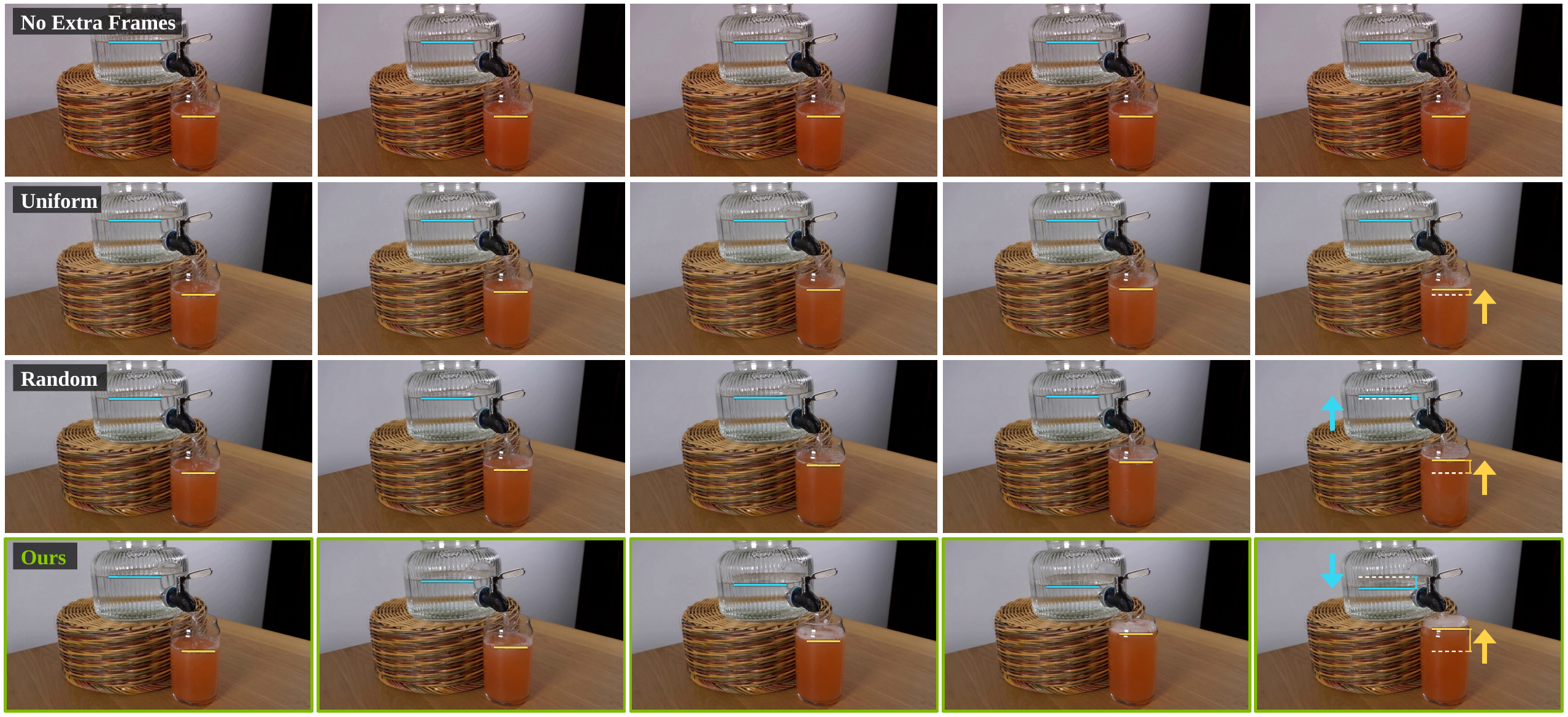}
\caption{\textbf{Qualitative comparison of observation strategies.} Compared with No Extra Frames, Uniform, and Random, our event-based strategy accurately captures coupled liquid-level changes, lowering the dispenser water level as the cup fills up.}
\label{fig:qualitative_ablation}
\end{figure*}

\section{Experiments}
\label{sec:experiments}

\subsection{Experimental Setup}
\label{sec:exp_setup}

\paragraph{Training setup.}
We use 41,276 training clips from NVIDIA's PhysicalAI-WorldModel-Synthetic-Physical-Interaction-Scenes~\cite{nvidia2026physicalinteraction}, WISA-80K~\cite{wang2025wisa}, and Physics101~\cite{wu2016physics101}. Each training sample consists of a 49-frame window sampled at 16 fps and $1280\times720$ resolution. We run OPD training for 300 iterations across 32 compute devices with 96\,GB memory each, using AdamW with a base learning rate of $2\times10^{-5}$. Students are initialized from Wan2.1-I2V-14B-720P Base~\cite{wan2025} or Cosmos 3 Nano 16B Base~\cite{nvidia2026cosmos3}. For both backbones, we train an interpolation teacher via supervised fine-tuning with sparse-frame conditioning. We randomly sample conditioning frames from the training videos. This exposes the teacher to diverse temporal observation patterns and improves its robustness. Consequently, Wan uses the VACE-SFT teacher, and Cosmos uses the SFT Keyframe teacher. Both teachers remain frozen during OPD. All \method\ variants initialize the student from the Base model, whereas the SFT Teacher variant uses the corresponding standard SFT teacher. Within each backbone, all observation variants share the exact same frozen teacher, student initialization, training data, and optimization recipe. During evaluation, all generators receive only the initial frame and text prompt.

\begin{figure*}[t]
    \centering
    \includegraphics[width=\textwidth]{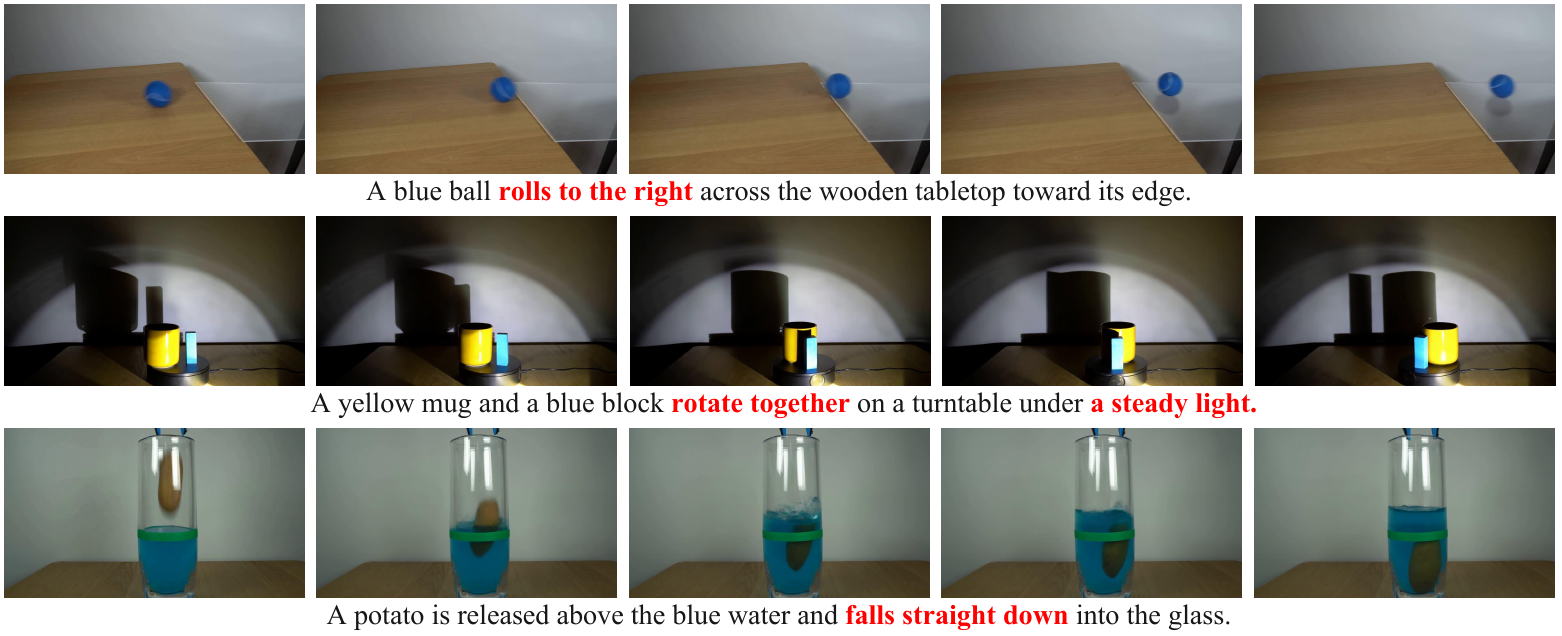}
    \caption{\textbf{Additional qualitative results.} \textbf{PhysEvent} faithfully captures diverse physical dynamics, including rigid-body rolling, shadow-consistent rotation, and free-fall fluid displacement.}
    \label{fig:more_vis}
\end{figure*}

\begin{figure}[!t]
    \centering
    \includegraphics[width=\columnwidth]{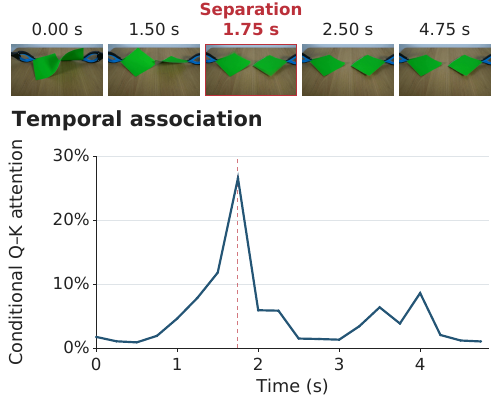}
    \caption{\textbf{Temporal association.}
    In a cutting-and-separation sequence with separation occurring at 1.75\,s, conditional Q--K attention for the transition query peaks sharply near the separation moment, accurately localizing the brief physical transition.}
    \label{fig:attention}
\end{figure}

\paragraph{Benchmarks and evaluation.}
We evaluate physical plausibility on Physics-IQ Verified~\cite{radsch2026verified} and Morpheus~\cite{tragoudaras2026morpheus}. We compute scores according to each benchmark's official evaluation protocol, with higher scores indicating better performance. On Physics-IQ Verified, we evaluate all 198 test conditions and report the mean and standard deviation of the aggregate score over eight generation seeds. We use prompts that we designed for Physics-IQ Verified, keeping the prompt for each test condition fixed across both backbones in our main experiments (Table~\ref{tab:main}) and all ablation configurations (Table~\ref{tab:selection}). For Morpheus, we report the mean evaluation score as an overall measure of physical plausibility.

\subsection{Main Results}
\label{sec:main_results}
\label{sec:qualitative}

\noindent\textbf{Quantitative Results.}
Table~\ref{tab:main} reports the single-frame I2V performance of \method\ on Physics-IQ Verified~\cite{radsch2026verified} and Morpheus~\cite{tragoudaras2026morpheus}. \method\ consistently achieves strong performance across both benchmarks and backbone families (Wan~\cite{wan2025} and Cosmos~\cite{nvidia2026cosmos3}), outperforming competitive pretrained and fine-tuned public baselines by clear margins. These results demonstrate the strong generalization and efficacy of our event-guided distillation framework, while requiring only the initial image and text at inference.

\noindent\textbf{Qualitative Results.}
Figure~\ref{fig:qualitative} illustrates physically coherent interactions generated by \method\ across both backbones. In the Cosmos~\cite{nvidia2026cosmos3} domino example, \method\ preserves the upright tiles on the opposite side of the duck while the tiles on the right topple, maintaining a spatially consistent response. In the Wan~\cite{wan2025} kettlebell example, \method\ captures the kettlebell descending onto the white cup and visibly flattening it, demonstrating a coherent progression from contact to deformation. These examples highlight the model's ability to generate consistent object-state transitions and plausible physical consequences of interactions. Furthermore, Figure~\ref{fig:more_vis} presents additional visualizations, demonstrating that \method\ faithfully captures broader physical dynamics ranging from rigid-body rolling and shadow consistency under rotation to gravitational free-fall with realistic fluid displacement.

\subsection{Ablation Studies and Analysis}
\label{sec:ablation}
\label{sec:morpheus}
\label{sec:attention}

Table~\ref{tab:selection} compares training configurations and observation selection strategies for the Wan and Cosmos backbones on both benchmarks. Event (Ours) achieves the highest score for both backbones on both benchmarks. Among the SFT variants, SFT + Keyframe Loss improves over standard SFT in all four comparisons, and the effects of SFT (Keyframe) and SFT Teacher vary across backbones and benchmarks. With the same number of observation frames, Event consistently outperforms Uniform and Random. Event also outperforms No Extra Frames; as shown in Figure~\ref{fig:qualitative_ablation}, only our event-based strategy faithfully captures the coupled liquid-level changes between the dispenser and the cup. Finally, Event (Off-policy), which uses noised ground-truth latents, scores lower than Event in all four comparisons, supporting the use of on-policy supervision along student rollouts.

Figure~\ref{fig:attention} further analyzes event timing through a cutting-and-separation example. For the text query describing this transition, conditional Q--K attention peaks sharply around the separation moment at 1.75\,s, confirming strong temporal association at brief physical transitions rather than static intervals. Accurately pinpointing such pivotal moments supplies the teacher with the most informative observations, further validating our event-guided distillation design.

\section{Conclusion}
\label{sec:conclusion}

We presented \textbf{\method}, a framework that combines privileged teacher observations with on-policy trajectory distillation for physically plausible image-to-video generation. Rather than fitting isolated training videos via supervised fine-tuning or keyframe reweighting, \method\ aligns student rollouts with a sparse-frame-conditioned teacher, providing corrective, interaction-aware supervision at student-visited states while preserving standard first-frame-and-text-only inference. Furthermore, concentrating privileged observations around key physical transitions effectively anchors state changes, yielding more informative guidance than uniform or random sampling. Evaluations across Physics-IQ Verified and Morpheus on Wan and Cosmos backbones confirm that \method\ consistently outperforms pretrained, fine-tuned, and standard distillation baselines in physical fidelity. More broadly, our work offers an inspiring perspective on leveraging training-only privileged signals to instill physical commonsense into generative models without incurring inference-time overhead. In future work, we plan to extend this paradigm to richer multimodal privileged signals and apply it to action-conditioned world models for embodied planning and robotics.

\section*{LLM Usage Statement}
We used ChatGPT to improve the grammar, wording, and
clarity of the manuscript. We also used Qwen3.8-Max
as an offline vision-language annotator to localize
key physical events in training videos for event-based
observation selection, as described in Section~3.3.
All suggested manuscript revisions were reviewed by
the authors, who take full responsibility for the final
content and the use of model-generated annotations.

{
    \small
    \bibliographystyle{ieeenat_fullname}
    \bibliography{main}
}

\end{document}